%% file: main.tex
\documentclass[11pt,a4paper]{article}
\PassOptionsToPackage{numbers,sort&compress}{natbib}
\input{simate-setup}
\input{preamble}
\input{content_macros}
\input{metadata}
\begin{document}
\maketitle
\input{paper_text/0_abstract}
\input{title_teaser}
\input{paper_text/1_introduction}
\input{paper_text/2_related_work}
\input{paper_text/3_method}
\input{paper_text/4_experiments}
\input{paper_text/5_conclusion}
\clearpage
\input{supplementary/supplementary}
\end{document}

%% file: simate-setup.tex
\ifdefined\XeTeXversion
  \usepackage{simate}
\else
  \usepackage{graphicx,xcolor,amsmath,amssymb,booktabs,caption}
  \usepackage{authblk,natbib,hyperref}
  \newcommand{\SimateLayout}[2]{#2}
  \newcommand{\SimateAtHeading}[2]{#1\par#2}
  \newcommand{\SimateFigurePair}[2]{%
    \begin{figure}\centering #1\end{figure}%
    \begin{figure}\centering #2\end{figure}}
  \newcommand{\SimatePanel}[1]{#1}
  \newcommand{\SimateTitleBreak}{}
  \newcommand{\SimateNote}[3]{\newcommand{#1}{\footnote{\textit{#3}\newline}}}
  \newcommand{\SimateAuthor}[3]{\author[#2]{#1#3}}
  \newcommand{\SimateAuthorBreak}{}
  \newcommand{\SimateAffiliation}[2]{\affil[#1]{#2}}
  \newcommand{\SimateAffiliationBreak}{}
  \newcommand{\SimateLink}[2]{\par\textbf{#1:} \url{#2}}
  \newcommand{\SimateSupplement}{\section*{Supplementary Material}}
\fi

\newcommand{\SimateBeginSupplement}{%
\appendix
\setcounter{figure}{0}
\setcounter{table}{0}
\setcounter{equation}{0}
\renewcommand{\thefigure}{S\arabic{figure}}
\renewcommand{\thetable}{S\arabic{table}}
\renewcommand{\theequation}{S\arabic{equation}}
\renewcommand{\theHfigure}{supp.\arabic{figure}}
\renewcommand{\theHtable}{supp.\arabic{table}}
\renewcommand{\theHequation}{supp.\arabic{equation}}
\SimateSupplement}

%% file: preamble.tex
\usepackage{xspace}
\usepackage[shortlabels,inline]{enumitem}
\ifdefined\XeTeXversion
\usepackage{etoolbox}
\setcitestyle{numbers,square,comma,sort&compress}
\hypersetup{
  pdftitle={CrossTTT: Cross-Embodiment Adaptation via Task-Agnostic Test-Time Training},
  pdfauthor={Shengzhe Gan, Zijian Wu, Xinglei Yu, Mazeyu Ji, Haowen Gong, Qiming Qiu, Kaiyan Xiao, Zhongyuan Bao, Fangneng Zhan}
}
\AtBeginEnvironment{tabular*}{\ifnum\value{table}=3\relax\footnotesize\setlength{\tabcolsep}{1.5pt}\fi}

\setlist[itemize]{beginpenalty=10000,before={\interlinepenalty=10000\relax}}
\else
\setcitestyle{numbers,square,comma}
\fi

%% file: content_macros.tex
\usepackage{array}
\newcommand{\method}{CrossTTT\xspace}
\newcommand{\benchmark}{CrossTTT-Bench\xspace}

\newcommand{\visualmod}{Visual FiLM\xspace}
\newcommand{\actionmod}{Action AdaRMS\xspace}
\newcommand{\adaptmod}{embodiment adaptation module\xspace}
\newcommand{\R}{\mathbb{R}}
\newcommand{\E}{\mathbb{E}}
\newcommand{\Lqry}{\mathcal{L}_{\mathrm{qry}}}
\newcommand{\Lsup}{\mathcal{L}_{\mathrm{sup}}}
\newcommand{\rms}{\operatorname{RMSNorm}}

\newcommand{\SplitDisplay}[2]{\SimateLayout{#1#2}{\begin{aligned}& #1\\& #2\end{aligned}}}
\newcommand{\ScaleSymbol}{\SimateLayout{\times}{\text{\texttimes}}}

%% file: metadata.tex
\title{CrossTTT: Cross-Embodiment Adaptation via \SimateTitleBreak Task-Agnostic Test-Time Training}
\date{}
\SimateNote{\EqualContribution}{*}{Equal contribution}
\SimateNote{\ProjectLead}{{\normalfont\textdaggerdbl}}{Project lead}

\SimateAuthor{Shengzhe Gan}{1,2}{\EqualContribution}
\SimateAuthor{Zijian Wu}{1,5}{\EqualContribution}
\SimateAuthor{Xinglei Yu}{1,4}{\EqualContribution}
\SimateAuthor{Mazeyu Ji}{1}{\EqualContribution\ProjectLead}
\SimateAuthorBreak
\SimateAuthor{Haowen Gong}{1,3}{}
\SimateAuthor{Qiming Qiu}{1,4}{}
\SimateAuthor{Kaiyan Xiao}{1,6}{}
\SimateAuthor{Zhongyuan Bao}{4}{}
\SimateAuthor{Fangneng Zhan}{7}{}

\SimateAffiliation{1}{Simate}
\SimateAffiliation{2}{Southern University of Science and Technology}
\SimateAffiliationBreak
\SimateAffiliation{3}{Shanghai Jiao Tong University}
\SimateAffiliation{4}{Fudan University}
\SimateAffiliation{5}{Nanjing University}
\SimateAffiliationBreak
\SimateAffiliation{6}{Tongji University}
\SimateAffiliation{7}{The Hong Kong University of Science and Technology}

%% file: paper_text/0_abstract.tex
\begin{abstract}
Replacing an arm or gripper can change both the policy's view of the scene and the motion produced by a command. Yet, observations and commands recorded during a robot’s own movements reveal how its hardware looks and moves, even if they are task agnostic. We introduce \method, which uses these records to adapt a pretrained robot policy without downstream task demonstrations. The policy conditions perception and action on a low-dimensional representation of the embodiment. We meta-train the update rule across tasks. For each training robot, we update its embodiment representation by predicting recorded commands from observed transitions. The adapted policy’s action-prediction error on separate data from the same robot supervises the update rule. At deployment, we optimize the new robot’s representation with all network weights frozen, then hold it fixed during task execution. We evaluate on \benchmark, a new benchmark covering 60 pairings of ten arms and six grippers across 11 simulated manipulation tasks. Four updates take 1.14 seconds for eight instances on 8 RTX 5090 GPUs. With an unseen arm and a familiar gripper, closed-loop success rises from 47.73\% to 62.12\%.

\SimateLink{Project page}{https://crossttt.github.io/}
\end{abstract}

%% file: title_teaser.tex
\begin{figure}[htbp]
\centering
  \includegraphics[width=\textwidth]{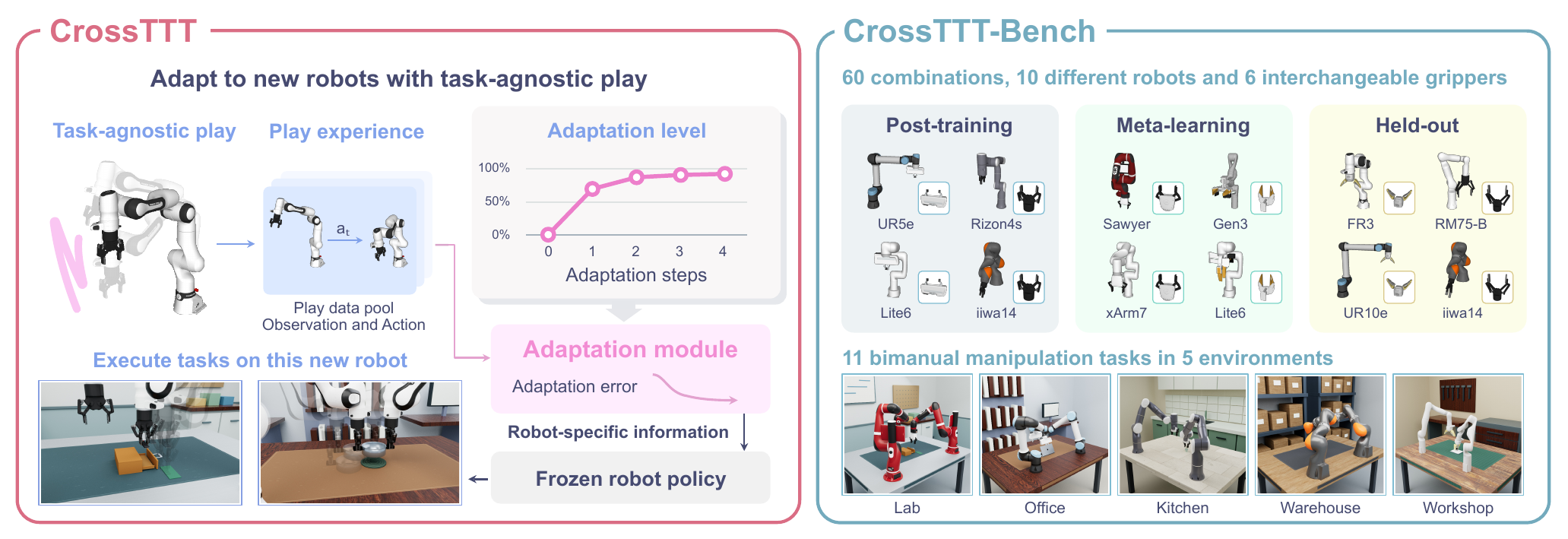}
  \caption{\textbf{Task-agnostic cross-embodiment adaptation with \method.} \textbf{Left:} \method uses a robot's past task-agnostic interactions to learn how its body looks and moves, enabling adaptation without demonstrations of the target task.
  \textbf{Right:} \benchmark contains 60 embodiments (10 arms × 6 grippers) and 11 manipulation tasks, with separate splits for post-training, meta-learning, and evaluation.}
  \label{fig:teaser}
\end{figure}

%% file: paper_text/1_introduction.tex
\section{Introduction}
\label{sec:introduction}

A robot that has learned to grasp an object may miss the same grasp after a change of gripper. Multi-robot datasets allow a single policy to learn manipulation skills across hardware~\cite{physicalintelligence2025pi05,octo2024,openx2023}. Even for the same task, a different gripper can change the wrist view and a different arm can change the motion produced by a command. Cloak shows that masking the gripper in wrist images improves transfer to a gripper of unfamiliar shape~\cite{piseno2026cloak}. SPACE finds that different robots may require different commands to realize the same end-effector motion~\cite{lee2026space}. The camera matters as well. RoVi-Aug isolates a loss in performance caused by a change in camera pose~\cite{chen2025roviaug}, and Xue et al.\ trace failures across wrist lenses to reliance on apparent object size~\cite{xue2026camerachoice}.

\begin{table}[t]
\centering
\caption{\textbf{Multi-embodiment simulation benchmarks.} Embodiments are reported as arms $\times$ grippers for complete pairings, or as a count otherwise. Shifts: separate arm-only, gripper-only, and joint tests; ``--'' means absent from the cited protocol. $^*$CompoSuite counts 256 combinations of arms, objects, obstacles, and objectives. $^\dagger$AnyBody counts 18 morphology categories, including procedural families. $^\ddagger$ZETA counts one downstream source and seven target configurations, including appearance variants; its 512 procedural pretraining embodiments are excluded.}
\label{tab:benchmarks}
\small
\setlength{\tabcolsep}{2pt}
\renewcommand{\arraystretch}{1.1}
\begin{tabular*}{\columnwidth}{@{\extracolsep{\fill}}lccc@{}}
\toprule
Benchmark & \shortstack{Arm/EE shifts} & Tasks & Embodiments \\
\midrule
CompoSuite~\cite{mendez2022composuite} & -- & $256^*$ & $4\times1$ \\
AnyBody~\cite{parakh2025anybody} & -- & 2 & $18^\dagger$ \\
DexMimicGen~\cite{jiang2025dexmimicgen} & -- & 9 & 3 \\
RoboTwin 2.0~\cite{chen2025robotwin2} & -- & 50 & 5 \\
RoboCasa-X~\cite{sridhar2026barx} & -- & 4 & 6 \\
ZETA~\cite{yan2026zeta} & Yes & 3 & $8^\ddagger$ \\
\midrule
\textbf{\benchmark} & \textbf{Yes} & \textbf{11} & $\mathbf{10\times6}$ \\
\bottomrule
\end{tabular*}
\end{table}

Fine-tuning on demonstrations from the new robot can recover task performance~\cite{octo2024,kim2024openvla}, at the cost of demonstrating the behaviors of interest again. Geometry-based methods such as Cloak can transfer zero-shot when a model of the new hardware is available~\cite{piseno2026cloak}. We study the information available in a robot's own history of work. A trajectory of putting away a spoon shows how the gripper occludes the utensil as it approaches and how far the arm moves after each command. Placing a phone upright calls for a different grasp on the same hardware. Transferring experience between these tasks requires the policy to identify what the spoon trajectory reveals about the robot itself.

We introduce \method, which learns a shared space of embodiment representations for a pretrained policy. An embodiment's location in this space conditions the visual features the policy reads and the actions it generates. An embodiment adaptation module updates this representation from logged transitions and commands through test-time training~\cite{hansen2021pad,sun2020ttt}. We initialize the module with inverse dynamics and meta-train it across tasks. On each training robot, the module updates the representation using one set of tasks; the adapted policy's action error on disjoint tasks trains the module. At deployment, only the embodiment representation is updated. The policy then holds it fixed and follows the downstream instruction.

Table~\ref{tab:benchmarks} compares the evaluation settings.
\benchmark combines a complete arm–gripper grid with a task-agnostic adaptation protocol: observations and actions recorded during the target robot’s own movements are used for adaptation before downstream task execution. This design measures adaptation gains separately for unseen arms, unseen grippers, and simultaneous changes to both.

We evaluate this transfer on \benchmark by varying the arm and gripper independently. On held-out combinations, four updates raise closed-loop success by 8.30 percentage points over the same policy with no update. The four steps, including encoding the support images, take 1.14 seconds for eight parallel instances on eight RTX 5090 GPUs. The gain is largest on unseen arms paired with familiar grippers. In a separate control, fitting the representation directly to demonstration actions reduces an offline prediction loss yet lowers closed-loop success.

Our contributions are as follows.
\begin{itemize}[leftmargin=*,nosep]
  \item We introduce \method, which uses a new robot's task-agnostic data to adapt perception and action through one shared embodiment representation.
  \item We meta-train an embodiment adaptation module to update the embodiment representation, using action error on disjoint tasks as supervision. At deployment, the update requires only logged observations and commands.
  \item We introduce \benchmark, with 26,400 demonstrations on 11 simulated tasks spanning all 60 combinations of ten arms and six grippers. Its design isolates the effect of changing the arm, the gripper, or both.
\end{itemize}

%% file: paper_text/2_related_work.tex
\begingroup\linespread{0.96}\selectfont
\section{Related Work}
\label{sec:related_work}

\noindent \textbf{Cross-embodiment generalist policies.}
A policy trained across different robots must express the same skill through different hardware. UniVLA learns task-relevant latent actions from video~\cite{bu2025univla}. X-VLA learns prompts specific to each data source~\cite{zheng2026xvla}, while LAP represents actions in language and demonstrates zero-shot transfer to unseen arms~\cite{zha2026lap}. Other policies use the target robot's experience. ICWM infers system properties from active probing~\cite{wang2026icwm}. Self-Adaptive VLA uses past rollouts to compensate for shifts such as actuation bias~\cite{zhang2026selfadaptivevla}. Embodiment-Classifier Guidance learns from successful actions on calibration tasks and guides a frozen policy on other tasks~\cite{han2026embodimentguidance}. \method uses observations and executed commands already recorded on other tasks to estimate a representation of the new embodiment.

\noindent \textbf{Visual differences across embodiments.}
Changing a gripper changes its silhouette and which parts of the object it occludes. Mirage replaces the target robot in the image with a rendering of the source robot~\cite{chen2024mirage}. Shadow applies a joint mask of the source and target robots~\cite{lepert2025shadow}. Cloak uses known robot geometry to mask the gripper in the wrist view and kinematics to transfer fingertip poses~\cite{piseno2026cloak}. UniLatent aligns visual features using paired simulated observations and fine-tunes with target demonstrations for real-robot transfer~\cite{ding2026unilatent}. Yang et al.\ find that diverse training views help under viewpoint changes, while paired demonstrations across robots are more effective under changes in gripper morphology~\cite{yang2026dataanalogies}. A change in the arm or controller can also change the motion produced by a command~\cite{lee2026space}. \method uses the command together with the images before and after execution to adapt both perception and action.

\noindent \textbf{Cross-embodiment benchmarks.}
CompoSuite combines 4 arms with object, obstacle, and objective choices into 256 settings to study generalization~\cite{mendez2022composuite}. AnyBody tests reaching and pushing across link configurations~\cite{parakh2025anybody}. RoboTwin 2.0 supports multiple platforms and 50 tasks for bimanual manipulation~\cite{chen2025robotwin2}; DexMimicGen provides nine tasks across three bimanual embodiments, including parallel-jaw grippers, dexterous hands, and a humanoid~\cite{jiang2025dexmimicgen}.

RoboCasa-X evaluates transfer from three source to three target embodiments on four tasks, using target-task demonstrations for fine-tuning~\cite{sridhar2026barx}. ZETA separates arm, ee, and joint shifts and distinguishes pretraining exposure~\cite{yan2026zeta}. As summarized in Table~\ref{tab:benchmarks}, \benchmark combines a complete arm--gripper grid with adaptation from task-agnostic data on target embodiment. Comparing zero and four updates within each hardward group measures the gain over the same policy without downstream task demonstrations.

\noindent \textbf{Test-time training for robotics.}
Test-time training optimizes an auxiliary objective at deployment~\cite{sun2020ttt}. Training can align these updates with prediction~\cite{bartler2021mt3,chen2023itta}. Meta-learning optimizes initializations and update rules~\cite{finn2017maml,antoniou2018mamlpp,li2017metasgd}, including adaptation in latent or context spaces~\cite{rusu2018leo,zintgraf2019cavia}. In robot control, PAD predicts actions between observations to adapt visual features~\cite{hansen2021pad}. TTT-VLA uses state prediction to optimize a prompt for a frozen policy~\cite{zhang2026tttvla}. Fast-weight updates encode context~\cite{sun2024tttlayers,zhang2025tttdoneright}; RoboTTT uses them to retain interaction history~\cite{jiang2026robottt}. SAVN learns a self-supervised interaction loss for navigation~\cite{wortsman2019savn}. SCOUT uses forward-dynamics errors to estimate physical properties online and trains updates against later actions in the same trajectory~\cite{li2026scout}. \method meta-learns an embodiment adaptation module to update the embodiment representation from logged task-agnostic transitions and commands. Action error on separate data from the same embodiment supervises meta-training.
\par\endgroup

%% file: paper_text/3_method.tex
\clearpage
\SimateAtHeading{%
\section{Method}
\label{sec:method}%
}{%
\begin{figure*}[!t]
\centering
\includegraphics[width=\textwidth]{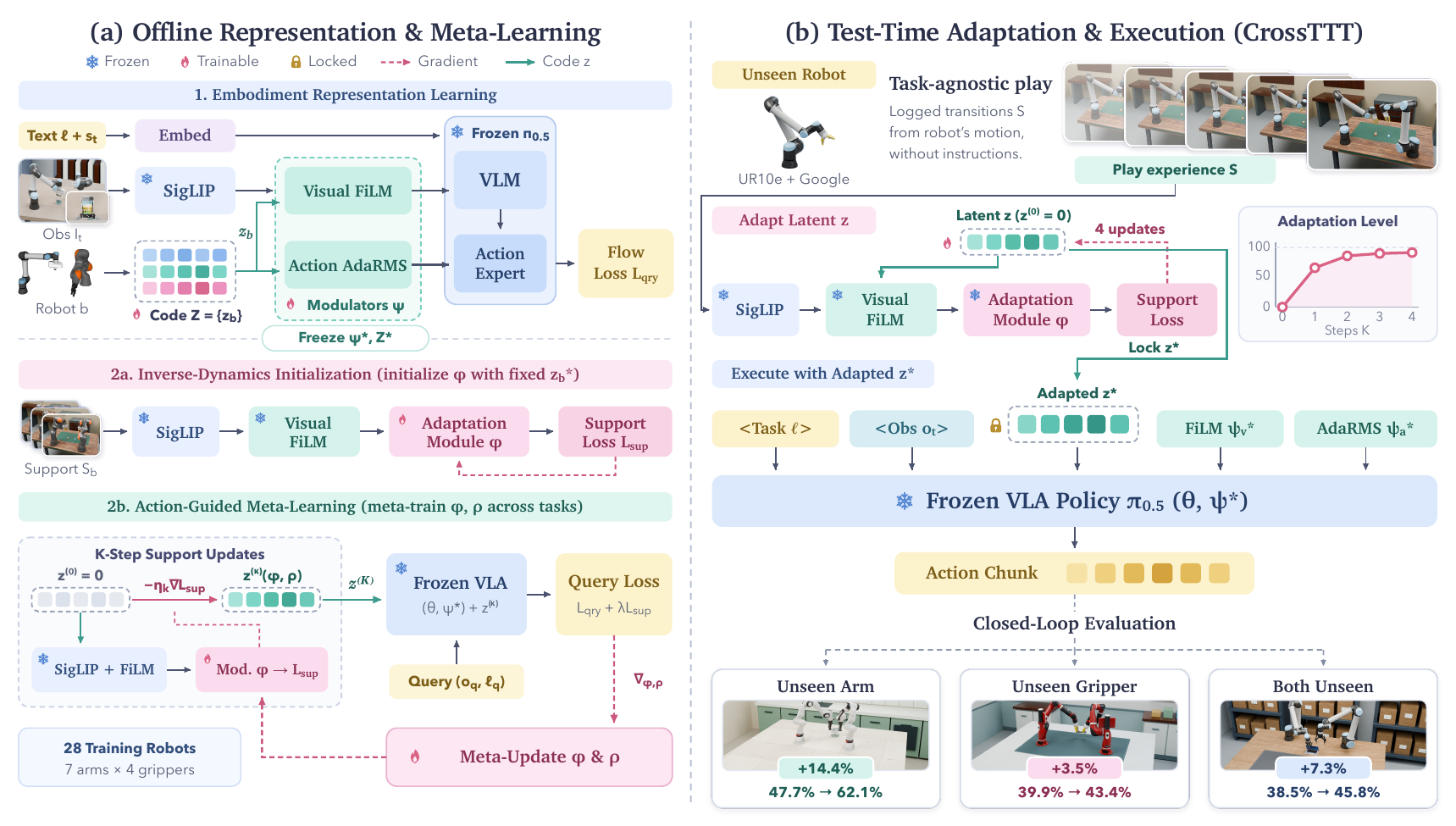}
\caption{\textbf{CrossTTT training and deployment.}
\textbf{(a)} Offline training with pretrained policy weights $\theta$ frozen:
(1) flow matching jointly learns embodiment codes $Z=\{z_b\}$ and modulators $\psi=(\psi_v,\psi_a)$;
(2a) inverse dynamics initializes the adaptation module $\phi$ at fixed training codes $z_b^\star$;
(2b) action-guided meta-learning optimizes $\phi$ and step-size logits $\rho$ by differentiating query action loss through $K$ support updates to $z$, with support and query drawn from disjoint tasks.
\textbf{(b)} On an unseen embodiment, four task-agnostic support updates adapt only $z$, with all network weights frozen.
The adapted code $z^\star$ is then held fixed during policy execution.
Bottom panels show held-out shifts and group-level success gains in percentage points ($K=0\to4$; Table~\ref{tab:main_results}).}
\label{fig:method}
\end{figure*}%
}

\method adapts a pretrained policy through an embodiment representation shared by perception and action (Fig.~\ref{fig:method}). An embodiment adaptation module updates this representation by predicting recorded commands from observed actions. We meta-train the module so that these updates reduce the adapted policy's action-prediction error.

\subsection{Problem Formulation}
\label{sec:formulation}

We encode an embodiment's representation as a code $z\in\R^{256}$. The policy $\pi_{\theta,\psi}(\cdot\mid o_t,\ell,z)$ generates an action chunk from an observation $o_t=(I_t,s_t)$, comprising multi-view images and robot state, and a language instruction $\ell$. Here $\theta$ contains the pretrained policy weights and $\psi$ the modulation weights. At deployment, observations and commands recorded during the robot's own movements form the \emph{support set} $\mathcal S$. Each transition $\xi_t=(I_t,I_{t+1},s_t,a_t,\Delta t_t)$ contains two image sets, the start state, the recorded command, and elapsed time. Only $z$ is optimized during adaptation; all network weights remain frozen.

\emph{Task-agnostic} refers to the support objective and its inputs: adaptation uses neither language instructions, task rewards, nor downstream task labels. Instructions are used for policy execution and for the query action predictions that supervise meta-training.

\ifdim\dimexpr\pagegoal-\pagetotal\relax<7\baselineskip\newpage\fi
\subsection{A Shared Embodiment Interface}
\label{sec:interface}

After source-policy post-training of $\pi_{0.5}$~\cite{physicalintelligence2025pi05}, we freeze $\theta$: the vision encoder, vision-language backbone, and native action expert. A shared code conditions two modulation branches, $\psi=(\psi_v,\psi_a)$, across tasks and both arms of the embodiment (Fig.~\ref{fig:modulation_interface}).

\SimateLayout{%
\noindent
\begin{minipage}[t]{0.40\textwidth}
\vspace{0pt}
\captionsetup{type=figure}%
}{\begin{figure}}
\centering
    \includegraphics[width=\linewidth]{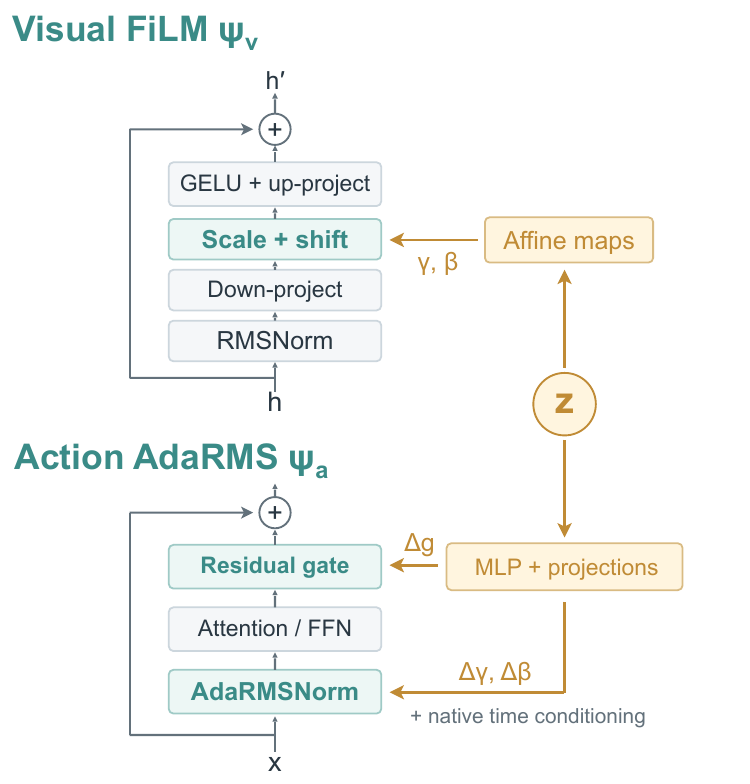}
\caption{\textbf{Embodiment-conditioned modulation.} A shared $z$ modulates visual features through FiLM (top) and the action expert through AdaRMS (bottom).}
\label{fig:modulation_interface}
\SimateLayout{%
\end{minipage}\hfill
\begin{minipage}[t]{0.56\textwidth}
\vspace{0pt}%
}{\end{figure}}
\noindent \textbf{Visual FiLM ($\psi_v$).}
For a frozen image token $h$, set $r=D(\rms(h))$. Visual FiLM~\cite{perez2018film} gives the modulated token $\widetilde h=T_{\psi_v}(h,z)$:
\begin{equation}
\SplitDisplay{\widetilde h=h+U\!\SimateLayout{\left(}{\text{(}}}%
  {\operatorname{GELU}\big((1+\gamma_v(z))\odot r+\beta_v(z)\big)\SimateLayout{\right).}{\text{).}}}
\label{eq:visual}
\end{equation}
Here $D$ and $U$ are affine down- and up-projections; scale $\gamma_v$ and shift $\beta_v$ are affine maps of $z$, and $\odot$ denotes elementwise multiplication. Zero-initializing $U$ preserves the original features. The same map processes support and query images, whose tokens enter the adaptation module and vision-language backbone, respectively.

\noindent \textbf{Action AdaRMS ($\psi_a$).}
Action AdaRMS conditions each attention or feed-forward sublayer $F_j$ of the frozen action expert:
\begin{equation}
\begin{aligned}
\widetilde x_j &= (1+\gamma_j)\odot\rms(x_j)+\beta_j,\\
x_j^+ &= x_j+g_j\odot F_j(\widetilde x_j).
\end{aligned}
\label{eq:action}
\end{equation}
\SimateLayout{\end{minipage}}{}
\par\medskip
Each scale, shift, and gate coefficient combines frozen flow-time conditioning with an increment from $z$. A two-layer SiLU MLP with separate projections predicts these increments, shared across action positions and sampling steps. The final normalization uses only scale and shift. Zero-initialized output projections preserve the native expert.

The support loss depends on $z$ through Visual FiLM, whereas policy action predictions depend on both branches. Freezing modulation weights during adaptation preserves gradients with respect to $z$, allowing support-driven updates to affect both perception and action.

\subsection{Task-Agnostic Test-Time Training}
\label{sec:adaptation}

\noindent \textbf{Embodiment adaptation module ($\phi$).}
The module attends to visual tokens from both frames and predicts the recorded command, conditioned on the start state and elapsed time. Writing the modulated tokens as $\widetilde H_t=T_{\psi_v}(E_\theta(I_t),z)$, its prediction is $\widehat a_t=f_\phi(\widetilde H_t,\widetilde H_{t+1},s_t,\Delta t_t)$, where $E_\theta$ is the frozen vision encoder. The command $a_t$ serves only as the prediction target; the module receives neither this command, the future measured state, nor task text.

\noindent \textbf{Support loss.}
The command-prediction error defines
\begin{equation}
\Lsup(\mathcal S,z;\phi)
=\frac{1}{|\mathcal S|}\sum_{\xi_t\in\mathcal S}
\ell_{\mathrm{cmd}}(\widehat a_t,a_t).
\label{eq:support_loss}
\end{equation}
Here $\ell_{\mathrm{cmd}}$ averages Huber errors with threshold 1 over coordinates and both arms within each command group, then gives translation, rotation, and gripper opening equal weight. Pose commands use the start TCP frame; gripper opening is absolute. Predictions and targets use source-policy normalization.

\noindent \textbf{Code updates.}
Every deployment instance starts from $z^{(0)}=0$, as in compact-context adaptation~\cite{zintgraf2019cavia}. At step $k$, a support group $\mathcal S^{(k)}$ updates the code:
\begin{equation}
z^{(k+1)}=z^{(k)}-\eta_k\nabla_z
\Lsup(\mathcal S^{(k)},z^{(k)};\phi).
\label{eq:update}
\end{equation}
The step sizes $\eta_k$ are parameterized by logits $\rho$ learned during meta-training. These parameters and all network weights remain fixed at deployment. After four updates, the adapted code is held fixed during task execution; no query labels or learned training code are required.

\newcommand{\BenchmarkOverview}{%
\begin{figure*}[t]
\centering
\includegraphics[width=\textwidth]{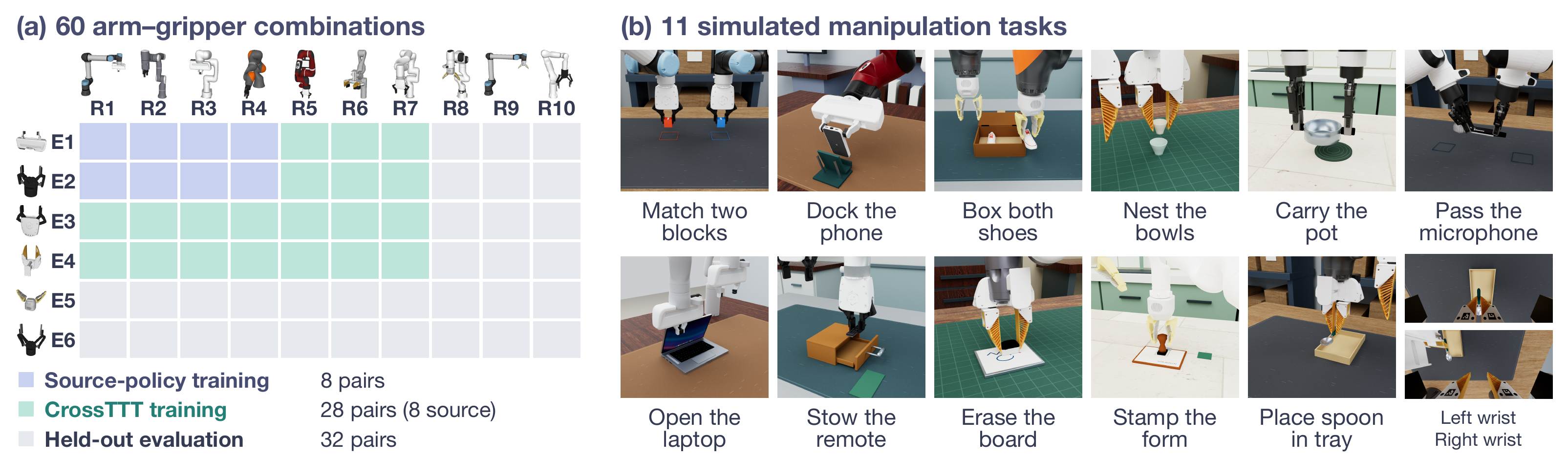}
\caption{\textbf{\benchmark overview.} (a) Arm--gripper combinations and splits. (b) Tasks and wrist-camera views.}
\label{fig:benchmark_overview}
\end{figure*}}
\SimateLayout{\BenchmarkOverview}{}

\subsection{Training Procedure}
\label{sec:training}

Training proceeds in three stages, with pretrained policy weights $\theta$ frozen throughout.

\noindent \textbf{Embodiment representation learning.}
We jointly learn modulation weights $\psi$ and a code table $Z=\{z_b\}$ for training embodiments using action flow matching~\cite{lipman2023flowmatching}. For a query example $(o,\ell,A)\in\mathcal Q$, we mix the action chunk $A$ with Gaussian noise $\epsilon$ at flow time $\tau$ to obtain $A_\tau=(1-\tau)A+\tau\epsilon$. The policy predicts the flow velocity $\widehat v=v_{\theta,\psi}(A_\tau,\tau,o,\ell,z)$, giving the query loss
\begin{equation}
\SplitDisplay{\Lqry(\mathcal Q,z;\psi)}%
  {=\E_{\mathcal Q,\tau,\epsilon}\!\left[\|\widehat v-(\epsilon-A)\|_m^2\right].}
\label{eq:query_loss}
\end{equation}
Here $\|\cdot\|_m^2$ denotes mean squared error over valid chunk positions and all native action channels; the mask $m$ excludes temporal padding. The resulting weights $\psi^\star$ and training codes $z_b^\star$ remain fixed in the subsequent stages.

\noindent \textbf{Inverse-dynamics initialization.}
We initialize $\phi$ by minimizing $\Lsup(\mathcal S_b,z_b^\star;\phi)$, predicting recorded commands from observed transitions~\cite{hansen2021pad}. This learns command prediction at the training codes; meta-learning then trains the effect of code updates on policy performance.

\noindent \textbf{Action-guided meta-learning.}
For each training embodiment $b$, we sample support transitions $\mathcal S_b$ and query action examples $\mathcal Q_b$ from different tasks and episodes. Starting from $z^{(0)}=0$, we unroll Eq.~\eqref{eq:update} for $K$ steps to obtain $z^{(K)}(\phi,\rho)$, then optimize
\begin{equation}
\begin{aligned}
\SimateLayout{}{&}\min_{\phi,\rho}\;\E_{b,\mathcal S_b,\mathcal Q_b,K}\big[\;\SimateLayout{}{\\}
&\Lqry(\mathcal Q_b,z^{(K)}(\phi,\rho);\psi^\star)\\
&+\lambda\Lsup(\mathcal S_b^{(0)},z_b^\star;\phi)\;\big].
\end{aligned}
\label{eq:meta}
\end{equation}
The auxiliary term, with $\lambda=0.1$, retains command-prediction supervision at $z_b^\star$. Within meta-learning, this training code appears only in the auxiliary term. We balance $K$ over one to four steps and differentiate through the complete update sequence to optimize only $\phi$ and $\rho$, keeping $\theta$, $\psi^\star$, and $Z$ fixed.

Query action error thus trains the adaptation module through the effect of its support-loss gradient on the updated code, rather than by directly supervising that code.

%% file: paper_text/4_experiments.tex
\clearpage
\SimateAtHeading{%
\section{Experiments}
\label{sec:experiments}%
}{%
\begin{table}[t]
\centering
\caption{Arm and gripper models in \benchmark.}
\label{tab:hardware}
\small
\setlength{\tabcolsep}{3pt}
\begin{tabular*}{\columnwidth}{@{\extracolsep{\fill}}ll@{\hspace{12pt}}ll@{}}
\toprule
\multicolumn{4}{@{}l}{\textbf{Arms}} \\
\midrule
R1 & UR5e & R6 & Kinova Gen3 \\
R2 & Flexiv Rizon4s & R7 & UFACTORY xArm7 \\
R3 & UFACTORY Lite6 & R8 & Franka FR3 \\
R4 & KUKA iiwa14 & R9 & UR10e \\
R5 & Sawyer & R10 & RealMan RM75-B \\
\midrule
\multicolumn{4}{@{}l}{\textbf{Grippers}} \\
\midrule
E1 & Panda & E4 & UMI \\
E2 & Robotiq 2F-85 & E5 & Google \\
E3 & xArm & E6 & Robotiq 2F-140 \\
\bottomrule
\end{tabular*}
\end{table}%
}

We evaluate closed-loop success, ablate the modulation branches and meta-learning, and analyze update behavior, cost, and learned representations.

\subsection{Benchmark and Experimental Setup}
\label{sec:setup}
\SimateLayout{}{\BenchmarkOverview}

\noindent \textbf{\benchmark.}
The benchmark combines ten arms and six end effectors into 60 embodiments across 11 manipulation tasks (Fig.~\ref{fig:benchmark_overview}; Table~\ref{tab:hardware}). Robot models are primarily sourced from MuJoCo Menagerie~\cite{menagerie2022github}.
For each embodiment and task, we generate eight demonstration trajectories in each of five environments, yielding $26{,}400$ trajectories in total.
Arms are numbered by split: source $\mathcal{R}_0=\{\mathrm{R1},\ldots,\mathrm{R4}\}$, additional training $\mathcal{R}_1=\{\mathrm{R5},\mathrm{R6},\mathrm{R7}\}$, and held-out $\mathcal{R}_2=\{\mathrm{R8},\mathrm{R9},\mathrm{R10}\}$. Source-policy post-training uses $\mathcal{R}_0\times\{\mathrm{E1},\mathrm{E2}\}$. All three subsequent stages use $(\mathcal{R}_0\cup\mathcal{R}_1)\times\{\mathrm{E1},\ldots,\mathrm{E4}\}$. The remaining 32 combinations test unseen end effectors, unseen arms, or both. ``Seen'' refers to exposure during these training stages.

\noindent \textbf{Implementation.}
The policy uses three $224\!\times\!224$ RGB views and a 20-dimensional bimanual state. It predicts 32-step action chunks with 14 physical action coordinates, padded to the native 32-dimensional flow-matching interface. Each arm state contains world-frame TCP position, the first two rotation-matrix columns, and measured gripper opening. All target poses in a policy chunk use the fixed chunk-start TCP frame. We retain source-policy normalization and use ten flow integration steps for action sampling. All full-policy post-training runs use a global batch size of 256 for 15k optimizer steps. Embodiment representation learning, inverse-dynamics initialization, and action-guided meta-learning run for 10k, 20k, and 10k optimizer steps, respectively. We use AdamW and exponential moving averages with decay 0.999. Peak learning rates are $10^{-4}$ for $\psi$, $10^{-3}$ for training codes, $10^{-4}$ for $\phi$ during initialization, $3\!\times\!10^{-5}$ for $\phi$ during meta-learning, and $10^{-3}$ for $\rho$. Effective batch sizes are 256 query chunks, 256 transitions, and 64 query chunks for the three stages. Training uses eight RTX 5090 GPUs. At deployment, only the 256-dimensional code is updated.

\noindent \textbf{Losses and controls.}
Support loss $\Lsup$ drives code updates; query loss $\Lqry$ evaluates them offline. Each diagnostic uses its own control: the matched training code for code substitution, and $z=0$ for the separate update-count and support-history evaluations. Direct action-loss adaptation uses a frozen representation-learning checkpoint.

\clearpage
\SimateAtHeading{%
\subsection{Closed-Loop Success}
\label{sec:main_results}%
}{%
\begin{table*}[t]
\centering
\caption{\textbf{Main results: closed-loop success (\%).} Source: R1--R4 $\times$ E1--E2. Held-out overall: 32 embodiments, excluding Source. Parameter counts include each offline-trained parameter once; for \method, they cover its three stages and exclude source-policy post-training. Deployment updates only its code. $^\dagger$Supervised reference trained on all 60 embodiments, including those evaluated (73.3\% across all 60); approximate equal-weight means of reported one-decimal rates. $\Delta$: percentage-point gains before rounding.}
\label{tab:main_results}
\small
\setlength{\tabcolsep}{3pt}
\renewcommand{\arraystretch}{1.08}
\begin{tabular*}{\textwidth}{@{\extracolsep{\fill}}lrrrrrr@{}}
\toprule
& Trained & Source & Seen arm & Unseen arm & Unseen arm & Held-out \\
Method & params. (M) & overall (8) & Unseen gripper & Seen gripper & Unseen gripper & overall (32) \\
\midrule
Full-policy post-training (60)$^\dagger$ & 3353.43 & 75.68 & 73.90 & 71.21 & 66.06 & 71.42 \\
\midrule
Expanded-policy post-training (28) & 3353.43 & 71.82 & 47.53 & 66.82 & 44.24 & 54.15 \\
Source post-training & 3353.43 & 82.95 & 35.71 & 51.06 & 34.24 & 41.19 \\
\midrule
\method, no adaptation ($K=0$) & 48.40 & 59.55 & 39.87 & 47.73 & 38.48 & 42.56 \\
\textbf{\method, four updates ($K=4$)} & 48.40 & 77.50 & 43.38 & 62.12 & 45.76 & 50.85 \\
$\Delta$ ($K=4$ vs.\ $K=0$) & -- & $+17.95$ & $+3.51$ & $+14.39$ & $+7.27$ & $+8.30$ \\
\bottomrule
\end{tabular*}
\end{table*}%
}

Four support updates raise held-out success from 42.56\% to 50.85\% ($+8.30$ percentage points; Table~\ref{tab:main_results}). Adapted success exceeds source post-training (41.19\%). Comparing $K=0$ and $K=4$ within \method isolates test-time code updates with network weights fixed.
\noindent \textbf{Transfer across embodiment shifts.}
Gains are 3.51 points for unseen grippers on seen arms, 14.39 for unseen arms with seen grippers, and 7.27 when both change. Both the update benefit and final success are strongest for arm transfer with a familiar end effector; unseen-gripper transfer remains more challenging in our evaluation.

\noindent \textbf{Source performance and supervised references.}
On the 8 source embodiments, updates raise success from 59.55\% to 77.50\%, below source post-training (82.95\%). Here $K=0$ uses a zero code; modulation still changes policy outputs despite the frozen backbone. Adaptation recovers much of the source-performance gap. The all-60 post-training row includes evaluation embodiments in training and therefore measures supervised performance on all combinations.

\subsection{Ablation Study}
\label{sec:ablation}

Table~\ref{tab:ablation} reports success rates across the 32 held-out embodiments after four updates. For the Visual FiLM ablation, we retain support-side FiLM for all four code updates and bypass it only during policy execution. Removing policy-side Visual FiLM or Action AdaRMS lowers success by 4.06 and 10.48 percentage points, respectively. Omitting action-guided meta-learning lowers success by 12.82 points, the largest decrease.

Action-guided meta-learning trains the adaptation module to update the code from zero, using action error on disjoint tasks as supervision. The training ablation shows that module initialization alone does not provide the full adaptation benefit. Both modulation branches contribute to control by allowing the adapted representation to condition visual processing and action generation. The larger drop without Action AdaRMS highlights the importance of adjusting action generation to the target embodiment.

\begin{table}[t]
\centering
\captionsetup{width=0.65\columnwidth}
\caption{\textbf{Component and training ablations.} Success rates for ablated variants and \method with four updates. Higher is better.}
\label{tab:ablation}
\small
\setlength{\tabcolsep}{3pt}
\begin{tabular*}{0.65\columnwidth}{@{\extracolsep{\fill}}lr@{}}
\toprule
Variant & Success rate (\%) $\uparrow$ \\
\midrule
w/o Visual FiLM & 46.79 \\
w/o Action AdaRMS & 40.37 \\
w/o action-guided meta-learning & 38.03 \\
\midrule
\textbf{Ours ($K=4$)} & \textbf{50.85} \\
\bottomrule
\end{tabular*}
\end{table}

\clearpage
\SimateAtHeading{%
\begingroup
\linespread{0.96}\selectfont
\setlength{\parskip}{3pt}
\subsection{Loss-Based Diagnostics}
\label{sec:objective_analysis}%
}{%
\SimateFigurePair{%
\includegraphics[width=\linewidth]{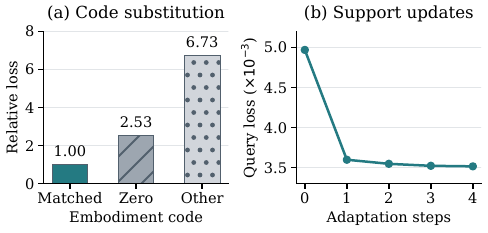}
\caption{Query loss under (a)~code substitution and (b)~support-driven code updates, on separate evaluation sets. Other averages mismatched codes. Both panels report query action loss.}
\label{fig:diagnostics}%
}{%
\includegraphics[width=\linewidth]{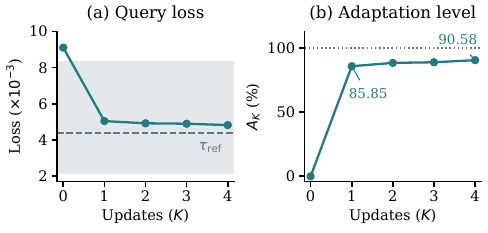}
\caption{\textbf{Selected single example.} (a) Query loss; dashed line: reference mean; shaded band: its 95\% bootstrap interval. (b) Adaptation level relative to that reference endpoint.}
\label{fig:reference_progress}%
}%
}

\noindent \textbf{Embodiment code conditioning.}
After embodiment representation learning, query flow-matching loss is 0.002003 with the matched code, versus 0.005067 with zero and 0.013489 averaged over mismatched codes (Fig.~\ref{fig:diagnostics}(a)). Action prediction thus depends on the code, which need not uniquely identify physical parameters.

\noindent \textbf{Query loss over support updates.}
Query loss falls from 0.004969 at $K=0$ to 0.003597 after one support update and 0.003515 after four: reductions of 27.61\% and 29.27\% (Fig.~\ref{fig:diagnostics}(b)). Most improvement occurs in the first update. The curve measures query loss after support-driven updates.

\noindent \textbf{Adaptation level.}
For each support--query pack, $L_0,\ldots,L_4$ are query losses before and after four support updates from $z^{(0)}$, with query examples, flow-matching noise, and time samples fixed. Query is used only for offline evaluation. Let $\tau_{\mathrm{ref}}$ be the mean four-step query loss of seven other packs from the same embodiment, excluding the displayed pack. For $L_0>\tau_{\mathrm{ref}}$, define the reference-relative adaptation level as
\begin{equation}
A_K=100\%\times\operatorname{clip}\!\left(
\frac{L_0-L_K}{L_0-\tau_{\mathrm{ref}}},\,0,\,1\right).
\label{eq:reference_progress}
\end{equation}
This maps the initial loss to 0\% and losses at or below the reference to 100\%.

For the selected example (Fig.~\ref{fig:reference_progress}(a)),
$\tau_{\mathrm{ref}}=0.00437098$; 20,000 bootstrap resamples
of the seven packs give a 95\% interval
$[0.00218169,0.00827848]$ for this mean.
The adaptation level after one to four updates is
85.85\%, 88.46\%, 88.94\%, and 90.58\%
(Fig.~\ref{fig:reference_progress}(b)).
This loss-based measure reflects the degree of adaptation to the target embodiment.

\noindent \textbf{Effect of support history.}
From an unadapted query loss of 0.004969, four updates with target-body history yield 0.003514 ($-29.3\%$). Shuffled action labels and other-body demonstrations instead yield 0.007394 ($+48.8\%$) and 0.012058 ($+142.7\%$). These controls indicate that the update depends on observation--action correspondence and that another body's history can harm target-body prediction.

\noindent \textbf{Direct action-loss updates.}
A direct alternative updates $z$ with support action flow-matching loss, using a checkpoint frozen after embodiment representation learning. On training embodiments, 64 SGD updates reduce mean query loss by 23.81\%, while shuffling support action labels increases it by 479.55\%. The update therefore depends on support action correspondence.

\par\endgroup

\subsection{Adaptation Cost}
\label{sec:efficiency}

\SimateLayout{%
\noindent\begin{minipage}[t]{0.49\linewidth}
\small
\setlength{\parskip}{2pt}%
}{}
Support updates avoid backward passes through the vision-language backbone and action expert. Four updates take 1.144\,s for eight parallel instances, including support image encoding (Table~\ref{tab:timing}). Per-instance costs are batch-amortized, not single-instance latency.

The added modules total 48.402M parameters (1.44\% overhead), all fixed at deployment. Only the 256-dimensional code is optimized; the \adaptmod is not needed for subsequent action generation.
\SimateLayout{%
\end{minipage}\hfill
\begin{minipage}[t]{0.48\linewidth}
\captionsetup{type=table,skip=6pt}%
}{\begin{table}}
\centering
\caption{Adaptation time on 8 RTX 5090, including support image encoding. $B$: parallel instances; cost: batch time divided by $B$.}
\label{tab:timing}
\footnotesize
\setlength{\tabcolsep}{2pt}
\begin{tabular}{@{}lrrr@{}}
\toprule
Update rule & $B$ & Batch time (s) & Cost (s/instance) \\
\midrule
\method, $K=4$ & 8 & 1.144 & 0.143 \\
Action FM, Adam32 & 4 & 39.047 & 9.762 \\
Action FM, SGD64 & 4 & 76.446 & 19.111 \\
\bottomrule
\end{tabular}
\SimateLayout{\end{minipage}\par}{\end{table}}

\clearpage
\SimateAtHeading{%
\subsection{Structure of the Learned Modulation}
\label{sec:representation}%
}{%
\SimateFigurePair{%
\SimatePanel{%
\includegraphics[width=\linewidth]{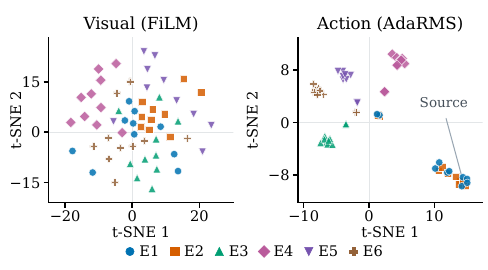}}
\caption{t-SNE of modulation decoded from $z$ after embodiment representation learning on all 60 combinations. Each point is an arm--end-effector pair; colors and markers denote end effectors. Trustworthiness at $k=10$: 0.678 (FiLM), 0.978 (AdaRMS).}
\label{fig:modulation}%
}{%
\SimatePanel{%
\includegraphics[width=\linewidth]{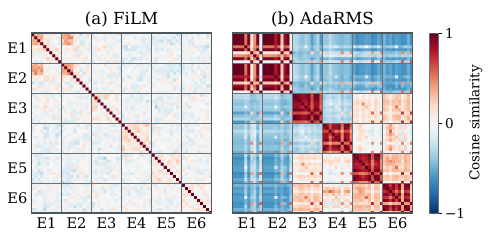}}
\caption{Cosine similarity across all 60 embodiments after representation learning. FiLM coefficients (a) and embodiment-dependent AdaRMS increments (b) are mean-centered across embodiments. Axes group E1--E6, each containing R1--R10.}
\label{fig:modulation_similarity}%
}%
}

We train embodiment representation learning on all 60 combinations and apply t-SNE~\cite{vandermaaten2008tsne} to the decoded \visualmod and \actionmod coefficients using Euclidean distance (Fig.~\ref{fig:modulation}). Trustworthiness at $k=10$ measures how well each projection preserves local neighborhoods.

In the action projection, ``Source'' denotes R1--R4 paired with E1 or E2, the 8 source-policy training combinations. They form a compact cluster. Samples with E3--E6 show grouping by end effector, including distinct E5 and E6 neighborhoods. End-effector grouping is clearer in the AdaRMS projection, which also has higher neighborhood trustworthiness.

In full coefficient space (Fig.~\ref{fig:modulation_similarity}), same-effector cross-arm similarity averages 0.080 for FiLM and 0.685 for AdaRMS (270 unique non-self pairs each), showing stronger within-effector alignment in AdaRMS.

The full-space analysis shows stronger same-effector alignment in AdaRMS than in FiLM, consistent with shared action conditioning across arms. The t-SNE plots visualize this local structure. Ablations show that removing either FiLM or AdaRMS reduces success.

\subsection{Qualitative Results and Failure Cases}
\label{sec:qualitative}

We inspect three pairs of rollouts from a separate evaluation of the meta-trained checkpoint. Each pair shares network weights, scene and policy seeds, and initial object states; the policies differ only in whether their embodiment representation receives four updates. Adaptation uses historical data from other tasks on the same embodiment, and the resulting representation remains fixed during execution.

\noindent \textbf{Behavior before and after adaptation.}
In \emph{Lift pot} (R10--E1), both policies lift and transport the pot toward its goal. With $K=0$, a loss of dual-hand grasp invalidates the carry even though the pot reaches the goal region. After adaptation, the policy completes the task while satisfying the carry condition. In \emph{Store remote} (R9--E2), both policies open the drawer and lift the remote, but only $K=4$ completes storage followed by drawer closure. These cases distinguish partial task progress from successful completion of the required manipulation sequence.

\noindent \textbf{Incomplete embodiment compensation.}
An updated $z$ can change the policy without fully compensating for the target embodiment, leaving errors in gripper alignment or motion. Support motions may not reveal all embodiment differences relevant to downstream control, even when their actions are predicted accurately. In \emph{Wipe board} (R5--E5), adaptation changes the end-effector trajectories, yet the policy still fails to erase any marked area.

\noindent \textbf{Physical capability limits.}
A second limitation arises when a task requires grasp or placement poses outside the target robot's reachable workspace. Even an accurately adapted representation cannot make these poses reachable: updating $z$ changes policy conditioning but does not extend the robot's physical reach. Such cases require changes to the task layout or hardware.

\noindent \textbf{Limitations.}
\method requires substantial offline meta-training to learn the embodiment adaptation module. Our benchmark keeps camera field of view and image resolution fixed across embodiments, focusing on arm and gripper changes under these controlled conditions. Embodiment adaptation is also bounded by the robot's physical capabilities: updating the code cannot expand its reachable workspace or overcome limitations in gripper dexterity.

%% file: paper_text/5_conclusion.tex
\section{Conclusion}
\label{sec:conclusion}

\method adapts a pretrained robot policy to new embodiments using logged interactions from other tasks. It meta-trains an embodiment adaptation module to update a shared embodiment code that conditions both perception and action. At deployment, only the code is updated, with all network weights frozen and no downstream task demonstrations. On \benchmark, four support updates raise closed-loop success on 32 held-out embodiments from 42.56\% to 50.85\%. These results support using experience from other tasks for embodiment adaptation, while transfer to unfamiliar grippers remains challenging.

%% file: supplementary/supplementary.tex
\begingroup
\brokenpenalty=10000
\SimateBeginSupplement
\input{supplementary/sec/S1_dataset}
\input{supplementary/sec/S6_support_protocol}
\input{supplementary/sec/S2_compute}
\input{supplementary/sec/S5_per_embodiment}
\clearpage
\input{supplementary/sec/S7_direct_action_fm}
\input{supplementary/sec/S4_film_capacity}
\clearpage
\endgroup

%% file: supplementary/sec/S1_dataset.tex
\section{Dataset and Benchmark Construction}
\label{sec:supp_dataset}

\subsection{Embodiments and Environments}

\begin{figure}[!htbp]
  \centering
  \includegraphics[width=\linewidth]{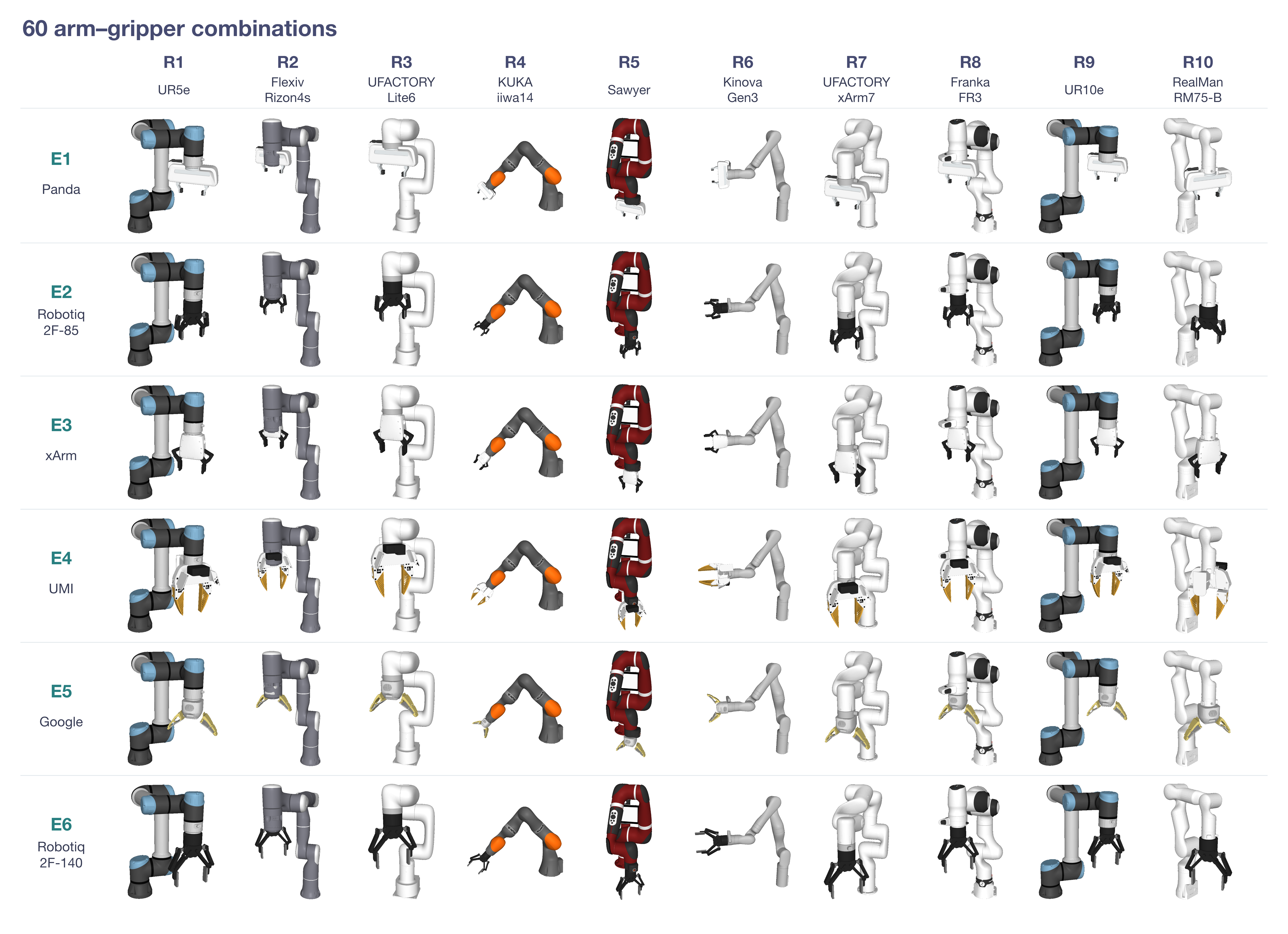}
  \caption{\textbf{The 60 arm--gripper combinations.} Columns show arms R1--R10; rows show grippers E1--E6. Each benchmark embodiment uses two copies of the illustrated combination.}
  \label{fig:supp_embodiment_grid}
\end{figure}

\benchmark pairs ten arm families with six grippers to form 60 bimanual embodiments for 11 tasks in five environments (Figure~\ref{fig:supp_embodiment_grid}). Both arms share the same family and gripper type. Models primarily come from MuJoCo Menagerie, with gripper-specific mounts and tool-center-point (TCP) definitions.

Laboratory, workshop, warehouse, kitchen, and office scenes share a tabletop workspace with model-specific arm mounting poses. Room backgrounds vary furnishings and appearance; task objects and fixtures define the physical manipulation workspace.

Demonstrations use Isaac Sim with PhysX dynamics, RTX rendering, and 20\,Hz control. A main camera and two wrist cameras record $640\times480$ RGB images, resized with aspect-preserving padding to $224\times224$ for the policy.

\begin{figure}[!htbp]
  \centering
  \includegraphics[width=\linewidth]{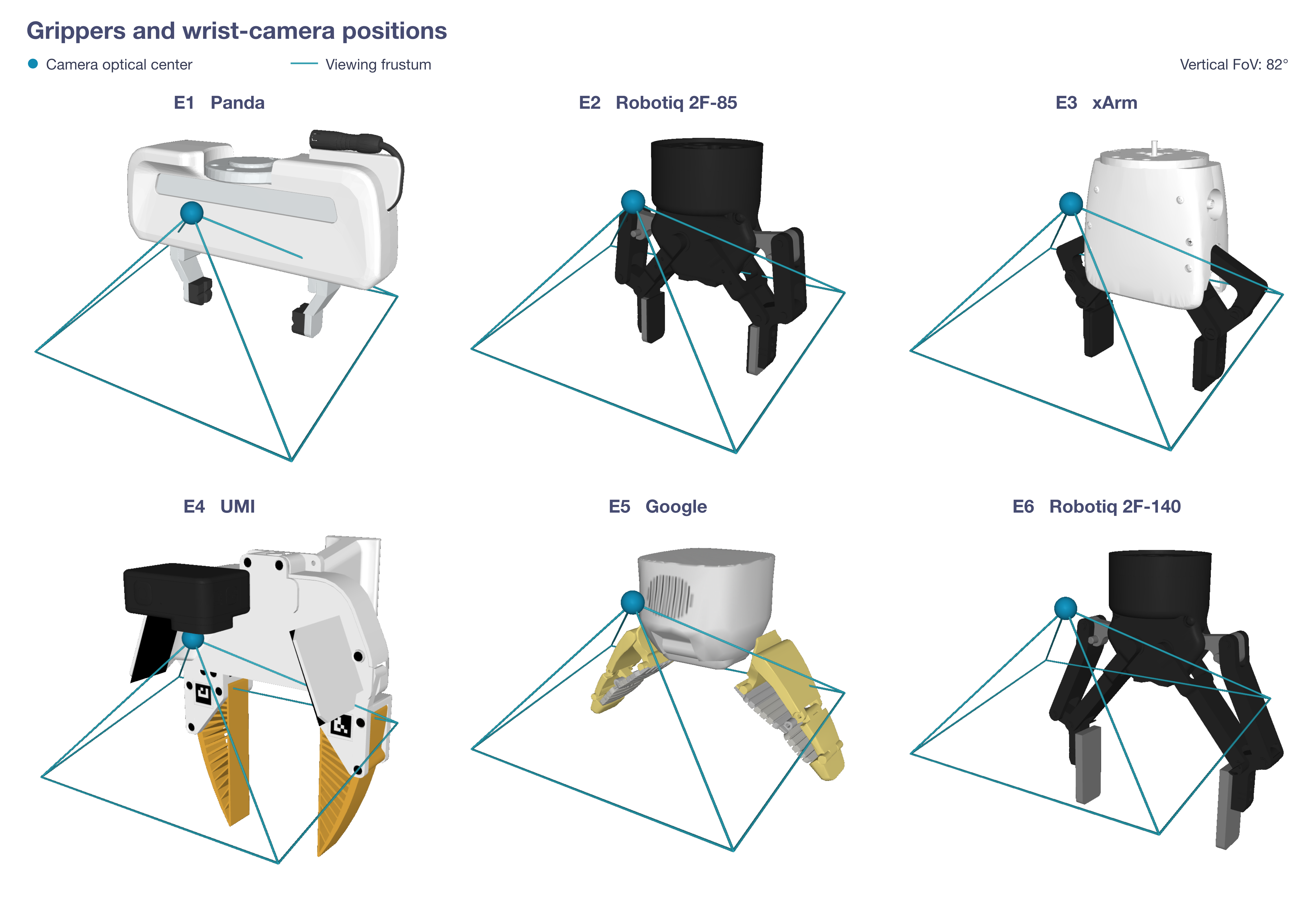}
  \caption{\textbf{Wrist-camera placement.} Spheres mark optical centers; outlines show viewing frusta. All six grippers use an $82^{\circ}$ vertical field of view.}
  \label{fig:supp_wrist_cameras}
\end{figure}

Wrist cameras use gripper-specific positions and a common vertical field of view of $82^{\circ}$ (Figure~\ref{fig:supp_wrist_cameras}).

\subsection{Demonstration Generation}

A scripted expert decomposes each task into approach, grasp, manipulation, and release phases. Simulator state and object-relative grasp definitions specify TCP targets; task routines coordinate the arms for operations such as transport and handover.

The planner solves inverse kinematics along interpolated Cartesian paths, with waypoint increments limited to 8\,mm and 0.04\,rad. Paths follow phase-specific contact rules covering the other arm and carried objects. Planning attempts a direct path followed by permitted alternative routes.

The expert advances phases using measured TCP poses and contacts. Accepted trajectories pass task-completion and recording checks and contain RGB observations, robot states, commands, and completion information.

Eight demonstrations per embodiment, task, and environment yield $60\times11\times5\times8=26{,}400$ trajectories.

\subsection{Observation and Action Representation}

Policy inputs are three RGB views, a language instruction, and a 20-dimensional bimanual state. Each arm contributes its world-frame TCP position, the first two rotation-matrix columns, and measured gripper opening.

The shared 14-dimensional action comprises TCP translation, a rotation vector, and normalized absolute gripper opening for each arm. TCP pose targets in each 32-step action chunk use the fixed chunk-start TCP frame. State and action normalization follow the source policy; actions are padded to its native 32-dimensional interface.

\subsection{Embodiment Splits}

Post-training pairs arms R1--R4 with grippers E1--E2 (eight embodiments). The three adaptation-training stages use arms R1--R7 with grippers E1--E4 (28 embodiments). Relative to these 28, the 32 held-out combinations include 14 with unseen grippers only, 12 with unseen arms only, and six with both unseen.

%% file: supplementary/sec/S6_support_protocol.tex
\section{Support Data and Test-Time Adaptation Protocol}
\label{sec:supp_support}

The learned support objective and Direct Action-FM share the following support-sampling and code-update protocol.

\subsection{Support Budget and Sampling}

Our learned support objective predicts recorded commands from local motion transitions, without language instructions, task labels, or rewards. Each transition $\xi_t=(I_t,I_{t+1},s_t,a_t,\Delta t_t)$ contains two image sets 0.05\,s apart, the initial robot state, the recorded command, and elapsed time.

We sample 16 starts from four episodes on the same embodiment, taking one per temporal quarter. Each update uses four samples, one per episode, and successive updates cycle through the four groups (Table~\ref{tab:supp_support_budget}). Meta-training balances $K\in\{1,2,3,4\}$ updates. The learned objective uses four updates at test time; Direct Action-FM reuses the pool for longer runs.

\begin{table}[htbp]
  \centering
  \small
  \caption{\textbf{Support budget and updates.} All settings use four groups of four samples.}
  \label{tab:supp_support_budget}
  \setlength{\tabcolsep}{6pt}
  \begin{tabular}{@{}lccc@{}}
    \toprule
    Quantity & Meta-training & Learned objective & Direct Action-FM \\
    \midrule
    Source episodes & 4 & 4 & 4 \\
    Sampled starts in the pool & 16 & 16 & 16 \\
    Samples per code update & 4 & 4 & 4 \\
    Code updates, $K$ & 1, 2, 3, or 4 & 4 & 32 or 64 \\
    Distinct starts used & $4K$ & 16 & 16 \\
    \bottomrule
  \end{tabular}
\end{table}

Robot deployment uses self-motion without object interaction, with the same 16-transition budget.

\subsection{Support–Query Partition}

For each embodiment, we form separate support and query sets satisfying
\begin{equation*}
  \mathcal T(\mathcal S_b)\cap\mathcal T(\mathcal Q_b)=\varnothing
\end{equation*}
where $\mathcal T(\cdot)$ denotes the task set. Support episodes are disjoint from parameter-training episodes, and support layouts are disjoint from training and evaluation layouts.

\subsection{Code Updates and Loss Functions}
\label{sec:supp_code_updates}

Each instance updates only the 256-dimensional code from $z^{(0)}=0$, keeping all network weights frozen:
\begin{equation}
  \SplitDisplay{g^{(k)}=\nabla_z\mathcal L(\mathcal S^{(k)},z^{(k)}),\SimateLayout{\qquad}{}}%
    {z^{(k+1)}=\mathcal U_k(z^{(k)},g^{(k)}),}
  \label{eq:supp_code_update}
\end{equation}
where $\mathcal U_k$ applies the optimizer. The learned objective uses gradient descent with fixed step sizes learned during meta-training. Meta-training optimizes query action error through these support updates. At test time, the final code stays fixed across five query episodes; query data and outcomes do not enter adaptation or stopping decisions.

Direct Action-FM uses the observation, instruction, and 32-step action chunk at each sampled start. It supplies gradients from the policy's native action flow-matching loss, averaged over 32 action coordinates with padded time steps masked. Its zero-code, Adam, and SGD conditions share the checkpoint after embodiment representation learning.

Adam uses learning rate 0.01, $\beta_1=0.9$, $\beta_2=0.999$, and $\epsilon=10^{-8}$. SGD uses step size $0.003/c_{\mathrm{FM}}$, where $c_{\mathrm{FM}}=4.50405\times10^{-5}$ is the median initial gradient RMS over 32 training packs, fixed at evaluation. SGD has no momentum, weight decay, or clipping. Both optimizers resample flow time and noise at each update. Optimizer settings and update counts were selected offline: Adam $K=32$ on 24 completed tuning packs, and SGD $K=64$ on the full 56-pack sweep.

%% file: supplementary/sec/S2_compute.tex
\section{Computational Resources}
\label{sec:supp_compute}

Main-experiment post-training uses $8\ScaleSymbol$ NVIDIA H100 GPUs. Embodiment representation learning, inverse-dynamics initialization, meta-learning, and deployment each use $8\ScaleSymbol$ NVIDIA GeForce RTX 5090 GPUs.

Pretrained policy weights remain frozen throughout the three adaptation-training stages.

Adaptation times include support-image encoding and measure batch wall time on eight GPUs; per-instance costs divide this time by batch size.

%% file: supplementary/sec/S5_per_embodiment.tex
\section{Per-Embodiment Success}
\label{sec:supp_per_embodiment}

Table~\ref{tab:supp_per_embodiment} reports $K=0\rightarrow K=4$ success across 60 embodiments, each evaluated on 11 tasks with five trials per task. Aggregate success rises from 46.91\% to 57.76\%; on the 32 held-out embodiments, it rises from 42.56\% to 50.85\%.

\SimateLayout{\par\medskip\noindent\begin{minipage}{\linewidth}}{\begin{table}}
  \centering
  \small
  \SimateLayout{\captionsetup{hypcap=false}}{}
  \SimateLayout{\captionof{table}}{\caption}{\textbf{Success across all 60 embodiments.} Entries are $K=0\rightarrow K=4$ success rates (\%), with 55 episodes per condition. Identifiers match Figure~\ref{fig:supp_embodiment_grid}. Rules separate post-trained (R1--R4), additional training (R5--R7), and held-out arms (R8--R10).}
  \label{tab:supp_per_embodiment}
  \setlength{\tabcolsep}{5pt}
  \renewcommand{\arraystretch}{1.25}
  \begin{tabular}{@{}lcccccc@{}}
    \toprule
    & \multicolumn{2}{c}{Post-trained grippers} & \multicolumn{2}{c}{Meta-added grippers} & \multicolumn{2}{c}{Unseen grippers} \\
    \cmidrule(lr){2-3}\cmidrule(lr){4-5}\cmidrule(l){6-7}
    Arm & E1 & E2 & E3 & E4 & E5 & E6 \\
    \midrule
    R1 & $70.91\rightarrow89.09$ & $54.55\rightarrow67.27$ & $40.00\rightarrow60.00$ & $49.09\rightarrow52.73$ & $41.82\rightarrow36.36$ & $47.27\rightarrow47.27$ \\
    R2 & $61.82\rightarrow78.18$ & $67.27\rightarrow80.00$ & $45.45\rightarrow63.64$ & $45.45\rightarrow56.36$ & $38.18\rightarrow16.36$ & $49.09\rightarrow29.09$ \\
    R3 & $41.82\rightarrow58.18$ & $50.91\rightarrow83.64$ & $38.18\rightarrow58.18$ & $34.55\rightarrow41.82$ & $25.45\rightarrow25.45$ & $36.36\rightarrow50.91$ \\
    R4 & $70.91\rightarrow83.64$ & $58.18\rightarrow80.00$ & $40.00\rightarrow52.73$ & $45.45\rightarrow50.91$ & $32.73\rightarrow36.36$ & $47.27\rightarrow54.55$ \\
    \midrule
    R5 & $67.27\rightarrow61.82$ & $58.18\rightarrow67.27$ & $49.09\rightarrow76.36$ & $58.18\rightarrow54.55$ & $43.64\rightarrow43.64$ & $43.64\rightarrow60.00$ \\
    R6 & $67.27\rightarrow72.73$ & $60.00\rightarrow85.45$ & $45.45\rightarrow58.18$ & $45.45\rightarrow65.45$ & $32.73\rightarrow38.18$ & $40.00\rightarrow54.55$ \\
    R7 & $49.09\rightarrow60.00$ & $45.45\rightarrow72.73$ & $47.27\rightarrow56.36$ & $45.45\rightarrow50.91$ & $32.73\rightarrow54.55$ & $47.27\rightarrow60.00$ \\
    \midrule
    R8 & $67.27\rightarrow78.18$ & $47.27\rightarrow67.27$ & $38.18\rightarrow60.00$ & $49.09\rightarrow54.55$ & $36.36\rightarrow49.09$ & $43.64\rightarrow50.91$ \\
    R9 & $69.09\rightarrow80.00$ & $58.18\rightarrow80.00$ & $38.18\rightarrow69.09$ & $47.27\rightarrow56.36$ & $43.64\rightarrow40.00$ & $47.27\rightarrow58.18$ \\
    R10 & $43.64\rightarrow43.64$ & $43.64\rightarrow61.82$ & $36.36\rightarrow45.45$ & $34.55\rightarrow49.09$ & $32.73\rightarrow34.55$ & $27.27\rightarrow41.82$ \\
    \bottomrule
  \end{tabular}
\SimateLayout{\end{minipage}\par\medskip}{\end{table}}

%% file: supplementary/sec/S7_direct_action_fm.tex
\begin{samepage}
\section{Direct Action-FM Results}
\label{sec:supp_direct_fm}

Figure~\ref{fig:supp_direct_fm_tuning} shows the full sweep over 56 tuning packs. The lowest reported loss occurs at SGD scale 0.003 with 64 updates; Adam with learning rate 0.01 also improves through 64 updates. Rings mark the configurations used for closed-loop evaluation.
\par
\end{samepage}

\SimateLayout{\par\medskip\noindent\begin{minipage}{\linewidth}}{\begin{figure}}
  \centering
  \SimateLayout{\captionsetup{hypcap=false}}{}
  \includegraphics[width=\linewidth]{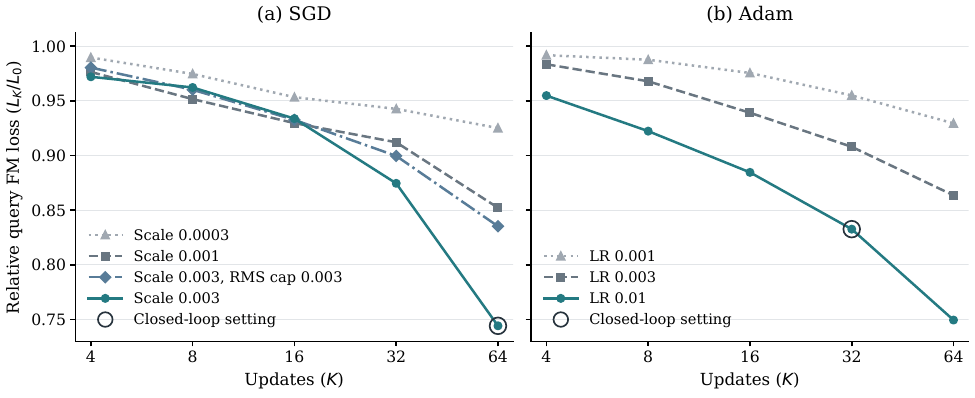}
  \SimateLayout{\captionof{figure}}{\caption}{\textbf{Direct Action-FM hyperparameter sweep.} Query FM loss is normalized to the zero-code baseline, $L_K/L_0=1-r_K/100$, using the reported percentage reductions $r_K$. Curves compare SGD scales and Adam learning rates over 56 tuning packs. The RMS cap bounds each code update. Rings mark the evaluated SGD $K=64$ and earlier-selected Adam $K=32$ configurations.}
  \label{fig:supp_direct_fm_tuning}
\SimateLayout{\end{minipage}\par\medskip}{\end{figure}}

Replacing the learned support-loss gradient with the action-FM gradient in Section~\ref{sec:supp_code_updates} improves unseen-arm configurations but degrades both groups with unseen grippers (Table~\ref{tab:supp_direct_fm}). Overall success drops by 3.64 percentage points with Adam and 2.84 points with calibrated SGD.

\SimateLayout{\par\medskip\noindent\begin{minipage}{\linewidth}}{\begin{table}}
  \centering
  \small
  \SimateLayout{\captionsetup{hypcap=false}}{}
  \SimateLayout{\captionof{table}}{\caption}{\textbf{Direct Action-FM closed-loop results by group.} Success-rate changes relative to the shared zero-code checkpoint, in percentage points (pp). Adam uses lr $=0.01$ and 32 updates; SGD uses scale $=0.003$ and 64 updates.}
  \label{tab:supp_direct_fm}
  \setlength{\tabcolsep}{10pt}
  \begin{tabular}{@{}lrrr@{}}
    \toprule
    Held-out group & Episodes & Adam $K=32$ (pp) & SGD $K=64$ (pp) \\
    \midrule
    Unseen arm & 660 & $+0.76$ & $+4.70$ \\
    Unseen gripper & 770 & $-6.62$ & $-7.40$ \\
    Both unseen & 330 & $-5.45$ & $-7.27$ \\
    \midrule
    Overall & 1,760 & $-3.64$ & $-2.84$ \\
    \bottomrule
  \end{tabular}
\SimateLayout{\end{minipage}\par\medskip}{\end{table}}

Direct FM fits the support actions, but its lower offline loss does not improve overall closed-loop success, suggesting support-set overfitting. Meta-learning trains update directions through their effect on action prediction for other query tasks.

%% file: supplementary/sec/S4_film_capacity.tex
\section{Visual FiLM Capacity}
\label{sec:supp_film_capacity}

Increasing FiLM width from 256 to 6,400 expands the visual module from 1.18M to 29.51M parameters ($\sim25\ScaleSymbol$), close to the 29.08M action module. The embodiment code stays 256-dimensional, and the action modulation architecture is fixed.

Both variants jointly train the action expert during representation learning and meta-learning with matched global batches and sample budgets, using 16 and 32 RTX 5090 GPUs, respectively. Evaluation compares $K=0$ with one update from four support transitions ($K=1$).

Table~\ref{tab:supp_film_capacity} reports 3,300 episodes per condition: 60 embodiments, 11 tasks, and five scenes per pair. Expanding FiLM improves $K=0$ by 4.36 percentage points but $K=1$ by only 1.27 points. The compact module gains 11.09 points from adaptation, versus 8.00 for the expanded module.

\begin{table}[htbp]
  \centering
  \small
  \caption{\textbf{Visual FiLM capacity.} Success rates include successful episodes out of 3,300 in parentheses. Parameters count the visual module; gain is $K=1$ minus $K=0$ in percentage points (pp).}
  \label{tab:supp_film_capacity}
  \setlength{\tabcolsep}{7pt}
  \begin{tabular}{@{}rrrrr@{}}
    \toprule
    FiLM width & Parameters & $K=0$ success & $K=1$ success & Gain (pp) \\
    \midrule
    256   & 1.18M  & 45.61\% (1,505) & 56.70\% (1,871) & $+11.09$ \\
    6,400 & 29.51M & 49.97\% (1,649) & 57.97\% (1,913) & $+8.00$ \\
    \bottomrule
  \end{tabular}
\end{table}

The 256-dimensional bottleneck uses about 4\% of the expanded module's visual parameters while retaining strong adapted performance and a larger adaptation gain. This makes it an efficient and effective choice for visual conditioning.